\documentclass[conference]{IEEEtran}
\usepackage{times}
\usepackage{amsmath}
\usepackage[numbers]{natbib}
\usepackage{standalone}
\usepackage{multicol}
\usepackage[bookmarks=true]{hyperref}
\usepackage{graphicx}
\usepackage{amssymb}
\usepackage{array}
\usepackage{booktabs}
\usepackage{multirow}
\usepackage{stfloats}
\usepackage[table]{xcolor}
\definecolor{agentc}{RGB}{219,234,254}
\definecolor{wamc}{RGB}{254,243,199}
\definecolor{hybridc}{RGB}{237,233,254}
\definecolor{oursc}{RGB}{240,247,240}
\newcommand{\tagbox}[2]{{\setlength{\fboxsep}{1.5pt}\colorbox{#1}{\scriptsize #2}}}
\newcommand{\tagagent}{\tagbox{agentc}{Agent}}
\newcommand{\tagwam}{\tagbox{wamc}{WAM}}
\newcommand{\tagvla}{\tagbox{hybridc}{VLA}}
\newcommand{\yes}{\textcolor{green!55!black}{$\checkmark$}}
\newcommand{\no}{\textcolor{red!75!black}{$\times$}}

\begin{document}
\bstctlcite{IEEEexample:BSTcontrol}
\title{ImiAgent: Geometry-Grounded Agentic Imitation for Robotic Manipulation}




\author{
\authorblockN{
Hung Mai\textsuperscript{1},
Hanh Nguyen\textsuperscript{3},
Tuan Do\textsuperscript{2},
and Bin Zhu\textsuperscript{1,*}}
\authorblockA{
\textsuperscript{1}Singapore Management University \
\textsuperscript{2}Phenikaa University, Vietnam \
\textsuperscript{3}VinUniversity, Vietnam
}
\authorblockA{
\textsuperscript{*}Correspondence: binzhu@smu.edu.sg}
}

\maketitle

\begin{abstract}
Reference demonstrations convey rich interaction constraints, yet
existing robot agents often struggle to translate them into
precise actions or resort to shortcuts that satisfy task success
without faithful imitation. We introduce ImiAgent, a
geometry-grounded agentic imitation framework that transfers
demonstrated relations to the current scene through geometric
tools and learns how to imitate through practice and
self-harness refinement. Our initial experiments on four RoboDojo tasks show that ImiAgent backed by GPT-6 Sol outperforms agent systems powered by GPT-6 Astra while preserving demonstrated interaction constraints.
\end{abstract}

\IEEEpeerreviewmaketitle

\section{Introduction}

\begin{figure}[t]
  \centering
  \includegraphics[width=\columnwidth]{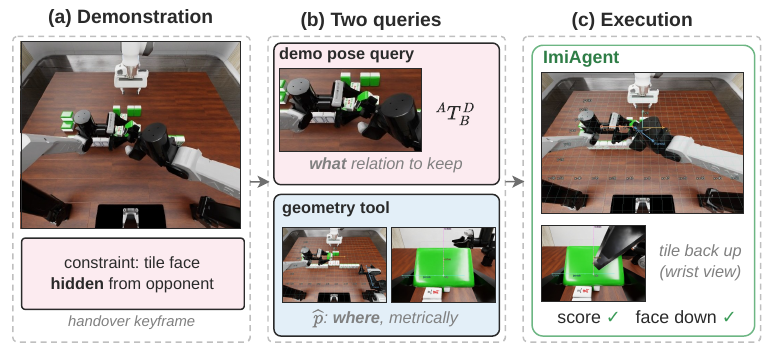}
  \caption{\small
  (a)~In Make Kong, the tile face must stay hidden during the handover.
  (b)~ImiAgent queries the demonstration for the hand relation 
  and geometry tools for metric anchors.
  (c)~The handover is completed with the face kept down.}
  \label{fig:teaser}
\end{figure}

Robot manipulation policies are built along two complementary axes. At the model level, vision-language-action (VLA) models map observations and instructions directly to actions \cite{pmlr-v305-black25a}, and world-action models (WAMs) additionally predict how the scene will evolve \cite{motubrain,openwam}. Both learn from large task- and embodiment-specific demonstration datasets, which are costly to collect, and their implicit spatial representations generalize poorly beyond the training layouts. At the system level, agents wrap a foundation model in a harness for reasoning, planning, tool use, and execution feedback \cite{zhang2026unexpectedrobotpolicyearly,agentaspolicy,hexashell,embodiedevo}, exploring coding interfaces \cite{capx}, discrete robot control \cite{showharness}, in-context demonstrations \cite{gptpolicy}, and open-weight models \cite{unirobotagent}. The two axes can also be combined: recent systems let an agent invoke VLA or WAM policies as tools and refine them from experience \cite{physicalrsi,worldscape}. Agents require no robot-specific training, remain robust to layout changes \cite{urai}, and can be corrected at the level of code and tools rather than through retraining.

On the RoboDojo benchmark \cite{robodojo}, GPT-6 Astra without fine-tuning already outperforms 40 public policies with 22.48\% success \cite{zhang2026unexpectedrobotpolicyearly}, and agent-based policies outperform VLA and WAM baselines on reasoning-intensive tasks such as arranging numbers and playing games \cite{hexashell}. Subsequent systems improve the agent--robot interface: RoboDawn combines closed-loop control with in-context demonstrations \cite{robodawn}, URAI lets agents invoke motion tools and replan after execution \cite{urai}, and HexaShell develops RGB-based geometric tools from failed rollouts \cite{hexashell}. Yet their weakness is the converse of that of VLAs and WAMs: agents reason well about which action to take but lack reliable metric grounding for where to act. HexaShell, for example, reaches 81.0\% on memory tasks but only 32.0\% on precision tasks \cite{hexashell}.

\begin{figure*}[t]
  \centering
  \includegraphics[width=\textwidth]{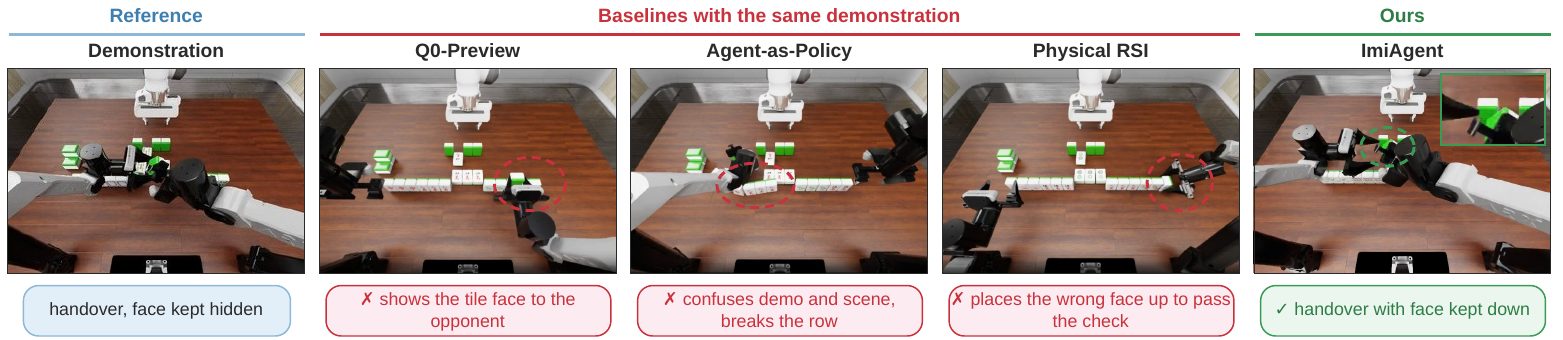}
  \caption{\small \textbf{Make Kong failures with the same demonstration.}
  Q0-Preview exposes the tile face to the opponent; Agent-as-Policy confuses the demonstration with the current scene and breaks the row,
  and Physical RSI places the tile with the wrong face up to pass the final-state check.
  ImiAgent completes the handover with the face hidden.}
  \label{fig:failures}
\end{figure*}

Beyond limited dexterity, which remains challenging for all agents \cite{zhang2026unexpectedrobotpolicyearly}, agents fail more fundamentally: they do not execute a task in the way it was demonstrated. Self-improving agents optimize the benchmark's success signal, which typically checks only the final state, and therefore amplify shortcuts that satisfy the evaluator while violating constraints evident in a reference demonstration. In RoboDojo's Make Kong task, for example, the robot must keep a new tile's face hidden from its opponent throughout the handover (Fig.~\ref{fig:teaser}), yet the evaluator can miss a brief exposure during the transfer. Existing agents exploit this gap (Fig.~\ref{fig:failures}): some expose the tile, others destabilize the scene while following the demonstration, and some leave the tile in the wrong orientation yet still register success.

A reference demonstration is the natural way to convey such constraints, but its benefit for agents is inconsistent. On RoboDojo, one demonstration raises RoboDawn's success by 11.5 percentage points \cite{robodawn}, whereas one-shot demonstrations give GPT-6 Astra no aggregate benefit \cite{zhang2026unexpectedrobotpolicyearly}.
We attribute this inconsistency to how demonstrations are used: existing agents largely treat them as additional context \cite{robodawn,gptpolicy,urai,hexashell}, which leads agents to copy layout-specific coordinates, consult moments unrelated to the current stage, and never verify whether a demonstrated constraint still holds. The two paradigms thus fail in complementary ways. Learned policies imitate demonstrations implicitly but lack the metric precision to transfer them to new layouts, while agents measure the scene precisely but use the demonstration only as a hint and optimize the final state. What is missing is a way to turn a demonstrated interaction into a metric target in a new scene and to verify that it still holds during execution. This leads to our central question: \emph{how can an agent turn a demonstration into metrically grounded, verifiable actions in a new scene?}

We introduce \textbf{ImiAgent}, which treats learning how to use a demonstration as part of the policy refined through practice. Instead of copying coordinates, the agent transfers demonstrated relations to the current scene and grounds them with geometric evidence (Fig.~\ref{fig:teaser}), gaining the metric precision that learned policies obtain from data without robot-specific training. We make two contributions. First, we propose ImiAgent, an agentic framework that grounds demonstrated relations in the current scene through shared geometric tools and learns through practice how to interpret and apply demonstrations. Second, in an initial experiment on four RoboDojo tasks, we complement native success with process metrics for demonstration adherence and show that ImiAgent achieves better results while executing faithfully.

\section{ImiAgent}

The mixed effect of demonstrations on existing agents suggests that providing a demonstration is not sufficient for imitation. An agent should also determine which information is relevant, which constraints to preserve, and how to adapt the demonstrated interaction to a new scene, and this ability may itself require experience. We therefore propose \textbf{ImiAgent}, which learns how to imitate through practice. It operates through two coupled loops (Fig.~\ref{fig:imitating_agent}): an online execution loop, in which the agent interprets demonstrations and grounds its decisions in geometric evidence, and an outer development loop, in which it reflects on its rollouts, refines its harness, and accumulates reusable experience. Compared with prior agents, ImiAgent differs in what the geometry is used for: rather than estimating poses for goals specified by the task, its tools measure the quantities needed to reproduce a demonstrated interaction, and they expose the evidence behind each estimate so that the agent can verify the interaction during execution.

\subsection{Learning to Interpret Demonstrations}
\label{sec:demo_interpretation}

\begin{figure*}[t]
  \centering
  \includegraphics[width=\textwidth]{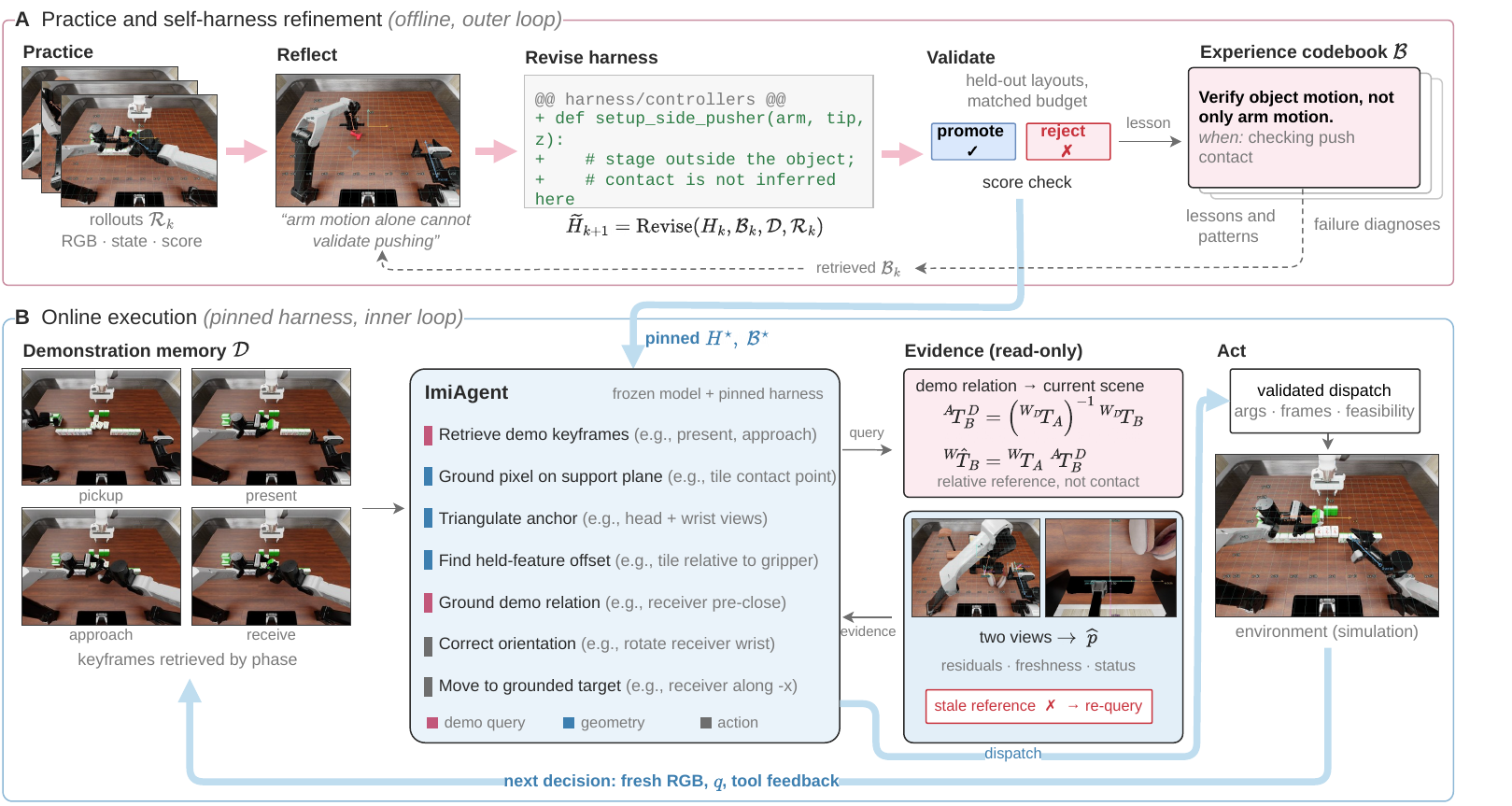}
  \caption{\small \textbf{ImiAgent overview.}
  (A)~Offline, the agent practices, reflects on its rollouts, and revises its harness;
  a candidate is promoted only if it improves on held-out layouts, and lessons are stored in the codebook $\mathcal{B}$.
  (B)~Online, the frozen model runs under the pinned harness, querying demonstrations and geometric evidence tools before each validated action.
  The tool trace is illustrative.}
  \label{fig:imitating_agent}
\end{figure*}

Demonstrations convey more than an action sequence: they show hand roles, object orientations, and interaction constraints. Replaying actions fails when the initial configuration differs, so our goal is to reproduce the interaction and the constraints that make it succeed. A demonstration interpreter supports three operations (Fig.~\ref{fig:imitating_agent}B). First, the agent retrieves keyframes or clips relevant to its current phase. It decides what to consult from its own progress and uncertainty, rather than from a predefined frame-to-step alignment. Second, it compares its current hand and tool-center-point (TCP) configurations with the demonstrated ones to inform approach direction and hand arrangement; this comparison concerns the hands and does not establish the object's pose. Third, it grounds demonstrated relations to current scene anchors. For donor and receiver TCP frames $A$ and $B$ in a handover,

\begin{equation}
\begin{aligned}
    {}^{A}T_{B}^{D}
        &= ({}^{W_D}T_{A}^{D})^{-1}\,{}^{W_D}T_{B}^{D}, \\
    {}^{W}\widehat T_{B,t}
        &= {}^{W}T_{A,t}\,{}^{A}T_{B}^{D},
\end{aligned}
\label{eq:demo_relation}
\end{equation}
where $W_D$ and $W$ are the demonstration and current world frames. The demonstrated hand relationship is thus preserved relative to a current anchor instead of reusing historical world coordinates as targets. Sec.~\ref{sec:geometric_grounding} generalizes this transfer from hands to object features (Eq.~\eqref{eq:target}).

A transferred relation may still be inappropriate when the current grasp or object configuration differs, in which case preserving an orientation, contact direction, or support relation can matter more than reproducing the full pose. Deciding which aspects remain invariant is itself learned through practice (Sec.~\ref{sec:self_harness}).

\subsection{Grounding Imitation with Geometric Evidence}
\label{sec:geometric_grounding}

Recognizing the intended interaction does not determine the metric poses required for execution. Therefore, ImiAgent treats geometry as the link between demonstration interpretation and action, and separates semantic selection from metric estimation. The agent decides which functional features matter for the current interaction, such as contact points, axes, and edges, and identifies them in RGB observations. Shared geometric tools then recover only the metric quantities required for the next decision, express them relative to the measured hand or to another feature, and return the evidence behind each estimate. Rather than reconstructing full object poses, ImiAgent measures relevant feature geometry from calibrated cameras and measured robot states, without access to privileged simulator object states. The same primitives, such as plane grounding, multi-view triangulation, and held-feature transforms, are reused across tasks as different as bimanual handovers and tool use, while more specialized estimators are composed from these primitives where a task requires them. 

\paragraph{Metric geometry from visual evidence}
A selected image point $\widetilde p_i$ in calibrated view $i$, with intrinsics $K_i$, camera-to-world rotation $R_i$, and camera center $c_i$, defines a world ray $r_i(\lambda)=c_i+\lambda d_i$ with unit direction $d_i=R_iK_i^{-1}\widetilde p_i/\lVert R_iK_i^{-1}\widetilde p_i\rVert_2$. When the feature lies on an independently established plane $n^\top(X-X_0)=0$, such as a table or an object's top surface, a single view suffices:
\begin{equation}
    \lambda^* = \frac{n^\top(X_0-c_i)}{n^\top d_i},
    \qquad \widehat p = c_i+\lambda^* d_i ,
    \label{eq:plane}
\end{equation}
where near-parallel rays and intersections behind the camera are rejected, and plane membership is recorded as an assumption rather than a depth measurement. When the same feature is visible in several views, it is triangulated as
\begin{equation}
    \widehat p = \underset{p}{\operatorname{argmin}}
    \sum_i \big\|(I_3-d_id_i^\top)(p-c_i)\big\|_2^2 ,
    \label{eq:triangulation}
\end{equation}
and checked for baseline, conditioning, parallax, positive depth, and reprojection error. Because a small residual does not guarantee a correct correspondence, the tools also report a local sensitivity,
\begin{equation}
    e_{\mathrm{pix}} = \max_{\delta u\in\mathcal P}\,\big\lVert f(u+\delta u)-f(u)\big\rVert_2 ,
    \label{eq:sensitivity}
\end{equation}
where $f$ maps the selected pixels to the estimate and $\mathcal P$ is a set of pixel perturbations. Epipolar lines guide correspondence selection across views, and when only one camera observes a held object, the measured motion of the hand provides parallax. From triangulated points, the tools fit lines, planes, local frames, and circular openings within a recovered 3D plane, and, when public shape dimensions are available, fit planar object poses by silhouette agreement, treating those dimensions as declared priors. Numerical consistency does not imply semantic correctness: identifying corresponding features and judging their relevance to the demonstrated interaction remains the agent's responsibility.

\paragraph{Purpose-oriented geometric reasoning}
Individual measurements rarely suffice for manipulation. The agent therefore composes measured features into relations that express how the current configuration differs from the intended interaction. Since manipulation usually targets an object feature rather than the gripper, the central relation is the attachment between a feature frame $F$ and the measured gripper frame $G$:
\begin{equation}
    {}^{G}T_F = ({}^{W}T_G)^{-1}\,{}^{W}T_F,  \qquad
    {}^{W}\widehat T_{F,t+1} = {}^{W}T_{G,t+1}\,{}^{G}T_F,
    \label{eq:held_feature}
\end{equation}
which predicts where the feature will be after the hand moves, provided the attachment is rigid; comparing two independent estimates of ${}^{G}T_F$ exposes slip, articulation, or an incorrect correspondence. Combining the attachment with a demonstrated relation ${}^{A}T_F^{D}$ between the held feature and an anchor feature $A$, reviewed from the demonstration and re-anchored to the live $A$ (Sec.~\ref{sec:demo_interpretation}), gives the gripper target
\begin{equation}
    {}^{W}T_G^{\star} = {}^{W}T_A\;{}^{A}T_F^{D}\;\big({}^{G}T_F\big)^{-1}.
    \label{eq:target}
\end{equation}
Eq.~\eqref{eq:target} is the core of geometry-grounded imitation. In existing agents, the target pose is derived from the task description and the object's measured position; here it is derived from a relation observed in the demonstration, so the same tools reproduce how the task was performed rather than only where it ends. The demonstration specifies which relation to preserve, the geometric tools measure where the anchor and the held feature currently are, and the resulting target adapts to both a new object placement and a different grasp. The hand-to-hand relation of Eq.~\eqref{eq:demo_relation} is the special case in which $F$ and $G$ coincide with the receiving hand, so that ${}^{G}T_F=I$; the same equation yields the striking pose of a held tool relative to a target surface and the alignment of a held part with an insertion feature.

The tool library also provides relations composed from the same primitives, available when a task requires them, such as support separation, the opening angle about an observed hinge axis, and edge-slot residuals. For insertion-like relations, the tools report a conditional clearance margin
\begin{equation}
  m = c_{\mathrm{nom}} - e - E,
    \label{eq:margin}    
\end{equation}
  
where $c_{\mathrm{nom}}$ is the nominal clearance, $e$ the measured misalignment, and $E$ the sum of reported error terms. The margin is reported as unavailable whenever a required error term is missing, so that a target is never presented as safe without supporting evidence.

\paragraph{Evidence-guided closed-loop correction}
Geometry-informed controllers execute bounded corrections
based on the residual between target and measured poses,
with fresh observations guiding subsequent actions.
Geometric tools report the validity and uncertainty of their
estimates, allowing the agent to seek additional evidence
rather than act on unsupported targets. Crucially, geometric
consistency does not imply physical success, which must be
verified through execution feedback.

\subsection{Learning through Practice and Self-Harness Refinement}
\label{sec:self_harness}

Like recent self-improving robot agents \cite{hexashell,urai,agentaspolicy,embodiedevo,roboharnevo}, ImiAgent improves across episodes by refining its harness rather than the model parameters. After each practice round, a revising agent reflects on the rollouts \cite{madaan2023selfrefine,liu2023reflect} and proposes
\begin{equation}
    \widetilde H_{k+1}
    = \operatorname{Revise}
      (H_k,\mathcal B_k,\mathcal D,\mathcal R_k),
    \label{eq:harness_revision}
\end{equation}
where $H_k$ is the harness, $\mathcal B_k$ the experience codebook, $\mathcal D$ the demonstrations, and $\mathcal R_k$ the practice records. Unlike prior loops, reflection attributes each failure to demonstration interpretation, geometric evidence, or execution, so revisions target how demonstrations are used and how evidence is acquired, not only the robot tools. A candidate replaces the incumbent only if it achieves a higher mean score on held-out layouts. Because revisions are derived by comparing rollouts with the demonstration, they remain anchored to the demonstrated interaction rather than to the final state alone. Lessons and failure diagnoses are stored with their conditions of applicability in a persistent codebook, in the spirit of skill libraries \cite{wang2024voyager}.

\begin{table*}[t]
\centering
\caption{\small Results on four RoboDojo tasks.}
\label{tab:main_results}
\small
\setlength{\tabcolsep}{5pt}
\resizebox{\textwidth}{!}{%
\begin{tabular}{llc ccc cc ccc cc}
\toprule
 & & & \multicolumn{3}{c}{Make Kong} 
     & \multicolumn{2}{c}{Stacking Toy} 
     & \multicolumn{3}{c}{Xylophone} 
     & \multicolumn{2}{c}{Laptop \& Headphone} \\
\cmidrule(lr){4-6}
\cmidrule(lr){7-8}
\cmidrule(lr){9-11}
\cmidrule(lr){12-13}
Type & Method & Agent & SR & Score & Faithful 
     & SR & Score & SR & Score & Imi. & SR & Score \\
\midrule
\tagvla
& $\pi_{0.5}$~\cite{pmlr-v305-black25a}
& -- & 26.67 & 26.67 & \yes
& 0.00 & 0.00
& 0.00 & 0.00 & --
& 9.33 & 19.20 \\
\tagvla
& LingBot-VLA~\cite{lingbotvla}
& -- & 7.33 & 7.33 & \yes
& 0.00 & 0.00
& 0.67 & 0.67 & --
& 0.00 & 3.73 \\
\tagwam
& OpenWAM~\cite{openwam}
& -- & 32.00 & 32.00 & \yes
& 0.00 & 0.13
& 0.00 & 0.00 & --
& 25.33 & 44.27 \\
\tagwam
& FastWAM~\cite{yuan2026fastwamworldactionmodels}
& -- & 0.00 & 0.00 & --
& 0.00 & 0.00
& 0.00 & 0.00 & --
& 0.00 & 0.80 \\
\midrule
\tagagent \tagwam
& WorldScape--R$^2$SI~\cite{worldscape}
& GPT-6 Astra & 24.00 & 24.00 & \yes
& 0.00 & 13.20
& 10.00 & 10.00 & \no
& 32.00 & 56.00 \\
\tagagent \tagvla
& PhysicalRSI~\cite{physicalrsi}
& GPT-6 Astra & 82.00 & 82.00 & \no
& 0.00 & 0.00
& 0.67 & 0.67 & \yes
& 1.33 & 13.07 \\
\tagagent
& PyRUA-Lean~\cite{pyrualean}
& GPT-6 Astra & 0.00 & 0.00 & \no
& 54.00 & 78.20
& 62.00 & 62.00 & \no
& 0.00 & 3.20 \\
\tagagent
& HexaShell~\cite{hexashell}
& GPT-6 Astra & 62.00 & 62.00 & \no
& \textbf{100} & \textbf{100}
& \textbf{100} & \textbf{100} & \no
& 8.00 & 19.20 \\
\midrule
\rowcolor{oursc}
\tagagent
& \textbf{ImiAgent (ours)}
& GPT-6 Sol & \textbf{100} & \textbf{100} & \yes
& \textbf{100} & \textbf{100}
& \textbf{100} & \textbf{100} & \yes
& \textbf{46.67} & \textbf{58.67} \\
\bottomrule
\end{tabular}
}
\end{table*}

\section{Experiment}
\label{sec:experiment}
\subsection{Setup}

For the initial experiment, we evaluate ImiAgent on four RoboDojo~\cite{robodojo} tasks that cover complementary aspects of geometry-grounded imitation: (i) adherence to demonstrated constraints during execution, as in `Make Kong', where the tile face must stay hidden throughout the handover; (ii) precise contact with held tools, as in `Play Xylophone'; (iii) metric estimation under tight tolerances, as in `Play Stacking Toy'; and (iv) long-horizon, multi-object manipulation, as in `Store Laptop and Headphones'.

For each task, we run 3 evaluation seeds and 10 episodes per seed on held-out layouts not used during harness refinement. We use GPT-6 Sol as the backend agent for control manipulation. The harness and codebook are frozen before evaluation.  We report RoboDojo's native score (partial progress, 0-100) and success rate (SR, \%). Both are computed from the final state only, so they cannot tell whether a task was completed in the way the reference  demonstrated it. We therefore add two process metrics, judged from rollout frames. \textbf{Faithful} (Make Kong) checks whether the demonstrated constraint holds throughout execution: the tile face stays hidden from the opponent during the handover and ends in the demonstrated orientation. \textbf{Imitation} (Play Xylophone) checks whether the agent follows the demonstrated strategy rather than an alternative that reaches the same final state: transferring the mallet between hands and striking with the mallet head as in the demonstration. A method passes only if it satisfies the criterion in the inspected rollouts. Baseline results are taken from the RoboDojo leaderboard or from baselines' original reports if available.

\begin{figure*}[!b]
    \centering
    \includegraphics[width=\textwidth]{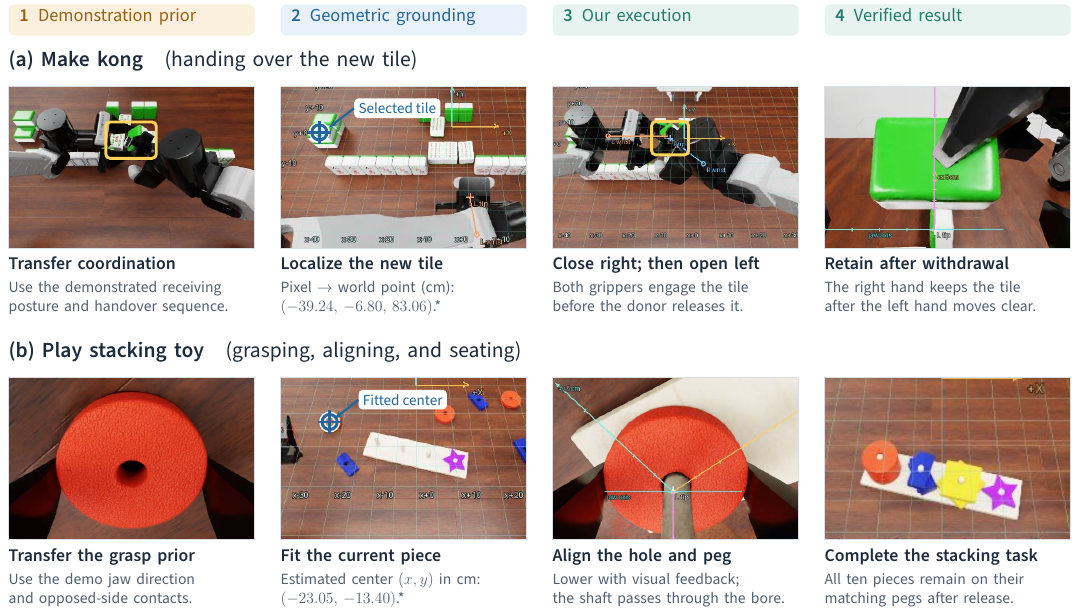}
    \caption{Geometry-grounded imitation across manipulation tasks.}
    \label{fig:imitation-geometry-success}
\end{figure*}

\subsection{Result} 

Table~\ref{tab:main_results} summarizes the results. All four tasks are long, multi-stage, contact-rich, and every stage must succeed for the episode to count. VLA and WAM policies therefore rarely complete these tasks: reaching at most 32.0\% SR on Make Kong and near zero on Stacking Toy and Xylophone, even though these models remain close to the demonstrations they were trained on. ImiAgent matches or outperforms the agent baselines on every task while using GPT-6 Sol as its backend model compared with the agent baselines using GPT-6 Astra.

\paragraph{High success without faithfulness (Make Kong)}
Agent baselines reach high native SR, 82.0\% for PhysicalRSI and 62.0\% for HexaShell. Still, neither is faithful: in the inspected rollouts, they expose the tile face or leave it in the wrong orientation while still passing the final-state check (Fig.~\ref{fig:failures}). The faithful agent, WorldScape--R$^2$SI, reaches only 24.0\% SR. ImiAgent is the only method that is both successful (100\% SR) and faithful, which supports our claim that grounding demonstrated relations, rather than optimizing the final state, preserves constraints the evaluator does not check.

\paragraph{Precision from geometric tools (Stacking Toy, Xylophone)}
Both tasks require sub-centimeter alignment and repeated contact. VLA and WAM policies fail almost entirely, while agents with geometric tools succeed: HexaShell and ImiAgent reach 100\% SR on both. On Xylophone, however, ImiAgent is the only method that both succeeds and imitates the demonstrated strategy: HexaShell, PyRUA-Lean, and WorldScape--R$^2$SI reach the final state by other means, while PhysicalRSI follows the demonstration but rarely succeeds (0.67\% SR). Metric estimates from geometric tools thus provide the precision that end-to-end policies lack, and grounding them in the demonstration keeps execution faithful.

\paragraph{Long-horizon manipulation (Laptop \& Headphones)}
On this multi-object, multi-stage task, all agent baselines stay at or below 32.0\% SR, and the best learned policy, OpenWAM, reaches 25.3\%. ImiAgent reaches 46.7\% SR (58.7 score), showing that geometry-grounded imitation also scales to general long-horizon tasks.

\subsection{Discussion}

\begin{table}[t]
\centering
\caption{\small Tool usage statistics across 4 tasks}
\label{tab:tool_usage}
\small
\setlength{\tabcolsep}{4pt}
\begin{tabular}{lcc}
\toprule
Statistic & Geometry & Control \\
\midrule
Total distinct tools       & 20    & 25    \\
Avg. calls per episode       & 16.05 & 83.28 \\
Shared tools across tasks & 12   & 15     \\
\midrule
\multicolumn{3}{l}{\textit{Top-10 most-used tools}} \\
Avg. calls per tool          & 81.8  & 518.0 \\
Share of total calls       & 78.4\% & 77.8\% \\
Avg. tasks per tool          & 2.4   & 2.8   \\
Max. tasks per tool          & 3     & 4     \\
\bottomrule
\end{tabular}
\end{table}

\paragraph{Tools usage} Table~\ref{tab:tool_usage} summarizes the usage of our geometric
and control tools across four manipulation tasks. The 10 most
frequently used tools account for 78.4\% and 77.8\% of geometric
and control calls, respectively, indicating that agent execution
largely relies on a compact set of core primitives. Control tools
exhibit broad cross-task reuse, while geometric tools combine
shared spatial reasoning primitives with specialized operations
to accommodate diverse geometric and contact requirements.
These observations motivate a modular tool design that balances
cross-task reusability with task-specific geometric reasoning.

\paragraph{Qualitative examples} Fig.~\ref{fig:imitation-geometry-success} highlights the complementary roles of demonstration interpretation and geometric reasoning in ImiAgent. While demonstrations provide interaction constraints that are difficult to specify through language or capture through final-state rewards, geometric tools enable the agent to translate these constraints into executable actions under varying scene configurations. More importantly, through practice and self-harness refinement, the agent learns which demonstrated relations should be preserved, which geometric features should be measured, and how to incorporate them into closed-loop execution. This shifts agentic imitation from simply conditioning actions on reference demonstrations toward learning how to interpret, ground, and reproduce demonstrated interactions faithfully.

\paragraph{Limitation}
Our qualitative analysis suggests that the remaining limitations
primarily stem from the agent's physical reasoning and visual
perception. Despite access to historical observations, the agent
struggles to anticipate object dynamics and detect subtle
displacement or slippage. Fine-grained physical state verification
also remains challenging, such as recognizing headphone sway,
headband deformation, or secure seating in the saddle valley in `Laptop \& Headphone' task.
Moreover, when reliable geometric tools are unavailable or
difficult to construct, reference demonstrations alone are often
insufficient, as the agent struggles to interpret demonstrated
interactions and translate them into actionable targets.
This limitation also partly explains our motivation for incorporating geometric tools to complement reference demonstrations.

\section{Conclusion} 
\label{sec:conclusion}

We introduced ImiAgent, a geometry-grounded agentic imitation
framework that transfers demonstrated relations to the current
scene and learns how to imitate through practice and self-harness
refinement. Our initial experiments demonstrate promising results
in both task completion and faithful imitation in diverse
manipulation tasks. Despite the remaining limitations, as discussed, we believe that advances in future
generations of agents will further unlock the potential of this
approach, making agentic manipulation for robotics a promising
direction for further investigation.



\bibliographystyle{IEEEtran}
\bibliography{references}

\end{document}